\documentclass[manuscript]{acmart}

\usepackage[colorinlistoftodos]{todonotes}
\setuptodonotes{inline}
\usepackage{csquotes}
\usepackage{xcolor}
\usepackage{soul}
\usepackage{booktabs}
\usepackage{tabularx}

\AtBeginDocument{%
  }

\setcopyright{none}
\renewcommand\footnotetextcopyrightpermission[1]{}

\begin{document}

\title{Speaking To, Around, and About: Public Encounters with LLM-Powered Conversational Robots}

\author{Michael F. Xu}
\orcid{0009-0000-2632-2428}
\affiliation{%
  \institution{University of Wisconsin--Madison}
  \city{Madison}
  \state{Wisconsin}
  \country{USA}
}
\email{michaelfxu@cs.wisc.edu}

\author{Xinning He}
\orcid{0009-0009-4869-1051}
\affiliation{%
  \institution{University of Wisconsin--Madison}
  \city{Madison}
  \state{Wisconsin}
  \country{USA}
}
\email{xinning.he@wisc.edu}

\author{Christine P. Lee}
\orcid{0000-0003-0991-8072}
\affiliation{%
  \institution{University of Wisconsin--Madison}
  \city{Madison}
  \state{Wisconsin}
  \country{USA}
}
\email{cplee5@cs.wisc.edu}

\author{Bilge Mutlu}
\orcid{0000-0002-9456-1495}
\affiliation{%
  \institution{University of Wisconsin--Madison}
  \city{Madison}
  \state{Wisconsin}
  \country{USA}
}
\email{bilge@cs.wisc.edu}

\begin{abstract}
Conversational robots are typically designed to support exchanges between one user and one robot, an assumption that breaks down in public spaces. We report on findings from a two-and-a-half-month deployment of two LLM-powered robots in a university building, recording 1,021 unrecruited interaction sessions. Encounters were rarely dyadic: visitors spoke not only \textit{to} the robots but also \textit{around} and \textit{about} them, coaching one another, speaking on a companion's behalf, and reacting from the side. Because topics were not fixed in advance, visitors set the agenda, moving between information seeking, sociality, capability testing, provocation, and attempts to make the robots produce speech their designers had not written, all in front of companions and bystanders. The two-robot configuration further made identification, comparison, and addressee selection part of the encounter. Inputs were thus collectively produced, and public conversational robots should be designed for the encounter rather than the individual utterance.
\end{abstract}


\begin{teaserfigure}
  \includegraphics[width=\textwidth]{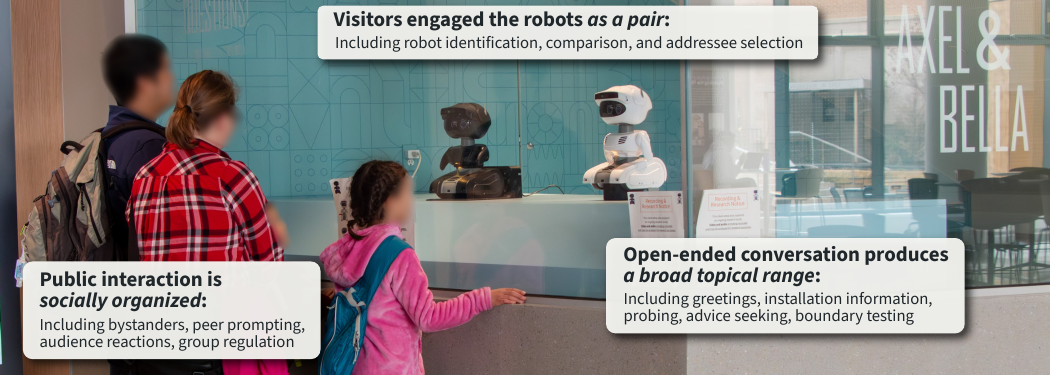}
  \caption{Visitors interacting with Axel and Bella, two LLM-powered conversational robots deployed in a glass enclosure in a public campus building. Encounters were frequently multi-party, with companions and bystanders shaping how the interaction unfolded. Drawing on over 1,000 recorded sessions, we examine the participation structures, topical range, and multi-robot dynamics that emerge in public deployments of open-ended conversational robots.}
  \Description{Photograph of three visitors facing two robots through the glass front of a public display. The black robot, Axel, stands on the left and the white robot, Bella, on the right. One visitor gestures toward the installation while two companions stand nearby. Visitors’ faces are blurred. Three callouts connect the scene to the paper’s findings: public interaction is socially organized (bystanders, peer prompting, audience reactions, group regulation); open-ended conversation produces a broad topical range (greetings, installation information, probing, advice seeking, boundary testing); and visitors engaged the robots as a pair (robot identification, comparison, and addressee selection).}
  \label{fig:teaser}
\end{teaserfigure}

\maketitle

\section{Introduction}
Conversational robots powered by large language models (LLMs) are beginning to appear in museums, healthcare settings, public information services, and other shared spaces~\cite{kim2024understanding,cherakara2023furchat,esteban2024using,koike2025drives}. Many conversational systems are designed around an exchange between one user and one system. In public settings, however, people rarely interact in isolation. Prior open-world dialogue research has shown that systems in these settings must manage multiple people whose engagement and conversational roles may change as they approach, join, speak, and leave~\cite{bohus2009models,bohus2011multiparty,bohus2014directions}.
Companions may suggest what to ask, react to an answer, or speak on one another's behalf; passersby may watch or join; and a robot's response may be heard by people who were never directly addressed. Treating each utterance only as an individual input can therefore obscure who helped shape it, whom it was meant for, and how the exchange affects others nearby. As conversational robots move into shared spaces, understanding this broader encounter matters for both interaction design and the management of potentially disruptive or inappropriate exchanges.

Research on public-facing robots has long examined how people approach, engage with, and respond to robots outside controlled laboratory settings~\cite{gockley2005designing,shiomi2006interactive,hayashi2007humanoid,kanda2010communication,sabelli2011conversational,brvsvcic2015escaping,salvini2010safe}. This work has documented social and instrumental uses, group interaction, role assignment, and forms of testing and abuse. Most of these systems, however, were limited to conversational topics and responses specified in advance. LLM-powered robots remain shaped by system prompts, safety mechanisms, and deployment choices, but visitors can introduce a much wider conversational agenda in the moment. They can move between information seeking, casual social talk, capability testing, and attempts to manipulate the system or elicit inappropriate speech. Scripted robots can also be provoked, but open-ended generation gives visitors a different object of testing: the boundaries of what the robot can be induced to say. In a public setting, those boundaries are tested in front of companions and bystanders, making the robot's response part of the surrounding social situation.

We examine these issues through a campus deployment of two LLM-powered conversational robots. The robots were housed in a glass-enclosed display and shared an overhead microphone. Signage introduced their names and provided example questions, including campus-related prompts. The installation was therefore a deliberately configured public setting: the enclosure prevented physical interaction, and the example prompts likely shaped some of what visitors asked. Within those constraints, however, participation was self-initiated. Visitors were not recruited, assigned a task, or organized into groups by the research team. Over two and a half months, the installation recorded 1,021 naturally occurring interaction sessions, allowing us to examine self-directed public encounters at a scale rarely available in laboratory studies.

Our analysis builds on Goffman's account of participation frameworks, which draws attention to the different positions people occupy around an exchange, such as being addressed, listening from the side, or looking on as a bystander, and to how these positions shift as interaction unfolds~\cite{goffman1981forms}. HRI research has applied these ideas mostly from the robot's side, showing that in structured group settings a robot can assign such roles through gaze and other cues~\cite{mutlu2009footing,vazquez2017towards}. Public encounters pose a different problem: participation is fluid, groups may form or dissolve around the installation, and people need not share a task or even an intention to interact. We use this lens to examine how members of the public organize participation among themselves when they encounter open-ended conversational robots on their own terms.

Our analysis surfaces three intertwined dimensions of these encounters. First, encounters were rarely dyadic: people spoke not only \textit{to} the robots, but also \textit{around} and \textit{about} them, with companions coaching one another, audiences shaping the exchange from the side, and bystanders sometimes joining midway. Second, visitors introduced a broad range of topics, from campus information and casual social talk to capability testing, relational questions, and provocative inputs. We also observed explicit jailbreak attempts, in which visitors repeatedly tried to override the robots' response restrictions, and examined how the system's fallback responses became part of these exchanges. Third, the presence of two co-located robots introduced an additional interactional problem, as visitors compared the robots, interpreted their relationship, and worked to establish which robot was being addressed and which had replied. Across these findings, what the robots received as input was often shaped by more than the person speaking. We therefore argue that the encounter, rather than the individual utterance or the user--robot dyad, is the more useful unit for understanding and designing public conversational robots.

Accordingly, we ask:

\begin{itemize}
\item \textbf{RQ1:} How is participation socially organized when people encounter LLM-powered conversational robots in a public setting?
\item \textbf{RQ2:} What topical range emerges when visitors can engage open-endedly with public conversational robots?
\item \textbf{RQ3:} What forms of interaction emerge around two co-located robots in these encounters?
\end{itemize}

Our objective is descriptive: to document how public encounters with a deployed, autonomous, open-ended conversational system are socially organized. This work makes three contributions:

\begin{itemize}
\item \textbf{Empirical:} We provide an in-the-wild account of 1,021 unrecruited interaction sessions with two autonomous LLM-powered conversational robots over two and a half months, covering the organization of participation, the topical range of open-ended conversation, and the forms of interaction specific to a two-robot installation, together with how often each pattern occurred in a systematically coded subset.
\item \textbf{Conceptual:} Building on participation frameworks, we describe how speaking and audience roles were distributed and shifted within groups, and how this shaped what public conversational robots received as input. We extend HRI accounts of participation, in which the robot assigns roles to the people around it, to self-organized, open-ended public encounters, and argue for the encounter, rather than the individual utterance or user--robot dyad, as the relevant unit of analysis.
\item \textbf{Design:} We derive implications for designing public conversational robots around whole encounters, socially lower-cost participation, challenging inputs, embodied capability legibility, and addressee selection in multi-robot settings.
\end{itemize}

\section{Related Work}

\subsection{Public Robots in the Wild}
There is a long tradition of deploying social robots in public settings and observing how people engage with them outside the lab. An early and influential example is CMU's Roboceptionist, a receptionist robot installed in a university building to investigate long-term interaction through a functional role and character-rich persona~\cite{gockley2005designing}. Around the same period, \citet{sabanovic2006robots} argued for observing human--robot interaction ``in the wild'' as a complement to laboratory studies. Subsequent field deployments included interactive humanoid guides at a science museum~\cite{shiomi2006interactive}, a communication robot providing directions and shopping assistance in a mall~\cite{kanda2010communication}, robot pairs performing for passersby at a train station~\cite{hayashi2007humanoid}, and a conversational robot embedded in an elderly care center~\cite{sabelli2011conversational}.
Where these robots talked with visitors, their replies were typically prepared in advance, with a human operator handling speech recognition in some deployments~\cite{kanda2010communication} and visitors limited to two response buttons in others~\cite{iio2017retaining}.
More recent work continues this line of inquiry by examining how people make sense of simple robots in public plazas~\cite{bu2025making}, how features of public space should inform robot design~\cite{pelikan2025making}, and how LLM-powered conversational robots function in field deployments~\cite{koike2025drives}.

Especially close to our setting, Bohus and Horvitz developed computational models for multiparty engagement in open-world dialogue. In an observational study, they deployed a conversational kiosk in a workplace common area, where the system tracked people as they approached, joined, and left an ongoing trivia interaction~\cite{bohus2009models}. Subsequent work examined how situated systems identify speakers and addressees and manage the conversational floor among multiple participants~\cite{bohus2011multiparty}. The Directions Robot extended this line of work to a humanoid robot deployed in an office building, surfacing practical challenges involving engagement, out-of-domain requests, and multiparty interaction~\cite{bohus2014directions}. These studies establish that public conversational interaction can be dynamic and multiparty. Their primary focus, however, was on how a system detects and manages engagement within bounded tasks and dialogue domains. Our work takes a complementary perspective by examining how visitors themselves organize participation and shape what public LLM-powered robots receive as input when conversation is not organized around a predefined task or narrow dialogue domain.

\subsection{Group and Multi-Party Interaction with Robots}
HRI research has increasingly recognized that robots are often encountered by groups rather than individuals, although non-dyadic studies remained a minority of HRI-conference papers through 2020~\cite{schneiders2022nondyadic}. \citet{sebo2020robots} review a decade of work on robots in groups and teams, documenting how the presence of multiple people changes interaction dynamics, and \citet{fraune2019human} show in naturalistic settings that group presence, characteristics, and norms all shape how people engage with robots. A related line of work examines how robots shape the social dynamics among \textit{the humans} around them: \citet{lee2012ripple} documented ``ripple effects'' in which a workplace robot influenced norms and interactions among coworkers well beyond its direct users, and \citet{sebo2018ripple} showed that a robot's behavior can shape trust dynamics within human teams. At the level of interaction mechanics, \citet{mutlu2009footing} demonstrated that a robot's gaze cues can assign participation roles (addressee, bystander, overhearer) to recruited participants, who conformed to the assigned roles in nearly all turns, and \citet{vazquez2017towards} showed how body orientation and gaze operate in group conversations with a robot. However, much of this work has examined structured settings such as teams, workplaces, or controlled group tasks, where group membership is fixed and the interaction is organized around a defined activity. Public encounters are different: groups assemble and dissolve spontaneously, membership shifts as passersby join and leave, and no predefined task structures the interaction. \citet{mueller2023island} observed this in a museum, where visitors approached an AI-driven Furhat robot in groups and the system struggled with the resulting multi-party dynamics. Work on incidentally copresent persons (InCoPs), people who find themselves near a robot without seeking to interact with it, has argued that HRI has largely overlooked this population~\cite{rosenthalvonderputten2020forgotten} and has begun to study their encounters in the field~\cite{moesgaard2022incidental}, and a video study of delivery robots on public streets cautions that labels such as bystander and passerby are too static for public encounters, in which people shift between ignoring, watching, and attending to a robot within moments~\cite{pelikan2024encountering}. The closest accounts of participation around a robot under these conditions are conversation-analytic studies that each examine one recurring practice, such as adults scaffolding children's answers to a museum guide robot~\cite{pitsch2020answering} and bystanders describing a robot's conduct on its behalf~\cite{rudaz2024playing}. Our work documents the participation structures that emerge under these open conditions across more than a thousand sessions and contributes a vocabulary for the roles and dynamics that arise when conversational robots are encountered in unstructured public settings.

\subsection{Public Interactive Systems and their Audience}
Beyond robots, HCI research has long studied what happens when interactive technology is placed in public, and in particular how the presence of others shapes interaction. \citet{brignull2003enticing} documented the social barriers people face when approaching large public displays, as well as the ``honey pot'' effect in which people interacting with a display draw others in~\cite{wouters2016uncovering}. \citet{michelis2011audience} proposed the audience funnel, a model of how passersby progressively transition from noticing a public display to directly interacting with it, and related work has mapped the design space of interactive public displays~\cite{muller2010requirements} and the challenge of noticing interactivity at all~\cite{muller2012looking}. Taking a performative view, \citet{reeves2005designing} analyzed interaction with public technology as something that is \textit{watched}, characterizing how a performer's manipulations and their effects are revealed to or hidden from spectators. Voice input adds to this exposure: in survey studies, people preferred to use voice assistants in private locations and were more cautious about disclosing private information when the input was conspicuous~\cite{moorthy2015privacy}.

Research on participation has shown how speakers and listeners jointly shape talk as it unfolds~\cite{goodwin2005participation}. Studies of public installations have likewise documented how visitors explore and make sense of exhibits together~\cite{heath2002crafting}. In public encounters with conversational robots, visitors' spoken questions can be overheard and evaluated by others, while open-ended responses can take the conversation in unexpected directions. We build on this work to examine how speakers, companions, and bystanders shape these encounters and what the robots receive as input.

\subsection{LLMs in Embodied and Social Robots}
A rapidly growing body of work explores what large language models make possible for embodied and social robots. \citet{cherakara2023furchat} demonstrated an embodied conversational agent combining LLM-driven open-domain dialogue with closed-domain information delivery and facial expressions. \citet{kim2024understanding} studied how LLM-powered robots change human-robot interaction, such as how the open-ended conversational ability raises user expectations. Open-ended conversation with machines has also long attracted abuse, sexual talk, and capability testing, documented in logs of an online chatterbot well before LLMs~\cite{deangeli2008hate}. In sustained home use, social robots have acted as conversational catalysts that enhance parent-child interaction~\cite{chen2025social}, and LLM-powered robots have served as conversational research instruments~\cite{xu2025exploring}. Closer to our current work, \citet{koike2025drives} deployed an LLM-powered conversational robot in a shopping mall over two days, identifying four motivations that drive people to approach a robot in the wild, and \citet{heisler2025andrea} clustered the requests visitors made to a ChatGPT-driven android during six days in a museum. \citet{schiffmann2025hi} and \citet{mueller2025generalizing} report on a Furhat information point that ran in a museum for three and a half weeks, with the LLM serving only as a fallback for questions outside a crafted knowledge base, and \citet{herath2025first} enrolled participants on site for a festival deployment of an LLM-powered humanoid. Aside from these, the emerging literature has largely examined LLM-powered robots in controlled settings, private homes, or short-term studies with recruited participants~\cite{abbo2026multiparty,esteban2024using,xu2026supporting,xu2026designing}. Public deployments in which an LLM generated every response for unrecruited visitors have so far been brief, and their analyses have centered on why visitors approached the robot and what they asked of it, with less attention to how the encounters themselves unfolded. Our work provides an account of two and a half months of such encounters with two LLM-powered conversational robots framed as open-ended conversational partners, examining both how the encounters were socially organized and what visitors talked about in them.

\section{Field Site and System}
\begin{figure}[t]
    \centering
    \includegraphics[width=\linewidth]{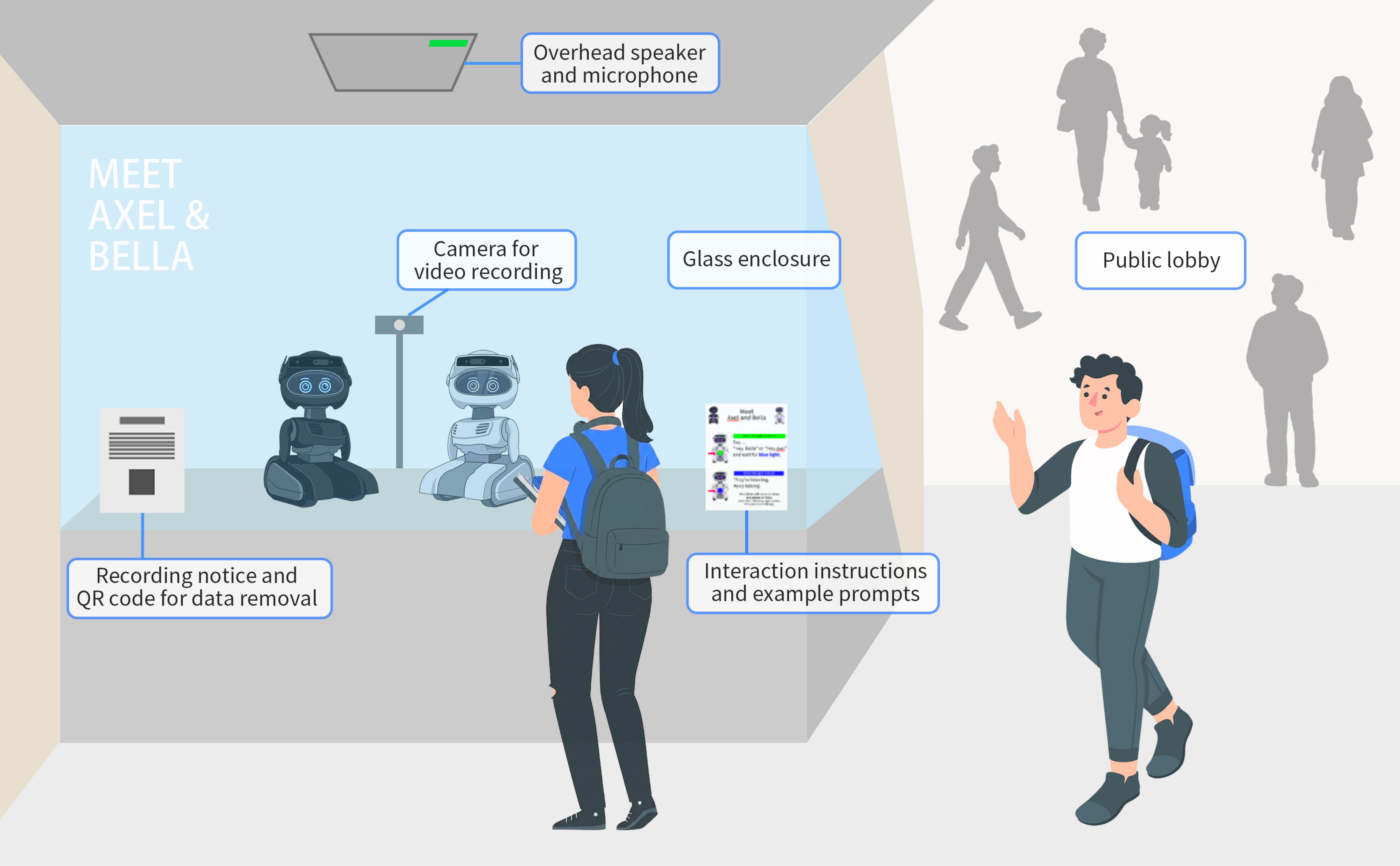}
    \caption{Overview of the deployment site and physical setup. Axel and Bella were situated inside a glass-enclosed display in a public university building lobby. Visitors interacted with the robots from outside the enclosure through an overhead microphone and speaker system, while a camera recorded interactions. Signage provided interaction instructions, example prompts, research information, and a QR code for requesting data removal.}
    \label{fig:deployment-site}
    \Description{Illustration of the display enclosure, recording equipment, and surrounding public lobby. Two robots stand apart inside the glass enclosure, with a recording camera behind and between them. A microphone and speaker are mounted overhead. Visitors approach from the lobby and interact through the glass. Signs provide recording information, a code for requesting data removal, interaction instructions, and example questions. Additional silhouettes indicate people passing through the surrounding space.}
\end{figure}

We deployed two Misty II robots, named Axel (black) and Bella (white), in a public area of a university campus, where students, staff, faculty, and visitors routinely passed through during everyday activities. The robots were placed inside a glass-enclosed display space. As part of the long-term setup, signs such as ``Meet Axel and Bella'' as well as example questions about the building and campus were posted on the glass panels. An overhead microphone and speaker system carried speech between visitors and the robots, and a camera on a stand behind the two robots recorded video of the interactions (Figure~\ref{fig:deployment-site}).

\paragraph{Two-robot configuration.}
We used two robots primarily because of the physical scale of the installation. A single Misty II would have occupied only a small portion of the display and provided a narrow focal point for visitors. Placing two robots apart was intended to create a wider interaction area and give visitors more than one place from which to engage. Prior work also suggests that a second robot can change how people attend to and arrange themselves around an interaction. \citet{hayashi2007humanoid} found that passersby were more likely to stop for two robots conversing than for a single robot. \citet{vazquez2014spatial} found that a co-located sidekick increased children's attention to spoken elements of an interaction and was associated with more uniformly distributed interpersonal distances. Unlike the primary--sidekick arrangement examined by~\citet{vazquez2014spatial}, Axel and Bella were presented as named peers with comparable capabilities. Visitors initiated interactions using ``Hey Axel'' or ``Hey Bella,'' making addressee selection an explicit part of the encounter, and prior open-world research has identified addressee detection as one source of situated interaction failure~\cite{andrist2017went}. This configuration allowed us to examine how visitors distinguished, compared, and selected between two otherwise similar robots.

\paragraph{Robot embodiment.}
Misty II is a 36~cm tabletop robot with a screen face showing two eyes, a head on a three-degree-of-freedom neck, short arms without hands, a tracked base, a multicolor chest LED, and a visible camera in its visor~\cite{misty2overview}. In the terms of \citet{deng2019embodiment}, it realizes a human design metaphor at a high level of abstraction: a face, head, and arms without a humanlike body. We chose it for three reasons: it is safe and robust for months of unattended operation inside an enclosure, its face and chest LED make system state legible from a distance, and two identical units can be given distinct identities through color, name, and voice. The choice carries known consequences. In a coaching task, people rated a physically present robot as more watchful and perceptive than a simulated or remotely present one~\cite{wainer2007embodiment}. The degree of anthropomorphism changes how intelligent and likeable otherwise identical assistants seem, though not in a simple linear way~\cite{schneiders2021anthropomorphism}, and a humanlike robot is rated more intelligent and socially present than a smart speaker~\cite{kontogiorgos2020embodiment}. Displayed capabilities such as speech also invite people to generalize to capabilities a robot does not have~\cite{kwon2016expectations}. A moderately anthropomorphic body may therefore raise expectations above those of a kiosk. Section~\ref{sec:embodiment-expectations} returns to how visitors tested those expectations.

The robots supported open-ended speech interaction rather than a fixed task flow. Along with their verbal responses, they moved their arms and heads (\textit{e.g.}, tilting or turning their heads) and showed facial expressions on their screen faces (\textit{e.g.}, confused or thinking).

\subsection{The System}
\label{sec:system}
The interaction pipeline was implemented as an event-driven system composed of three concurrently running modules coordinated through a local Redis message broker (Figure~\ref{fig:system}). The first module continuously captured raw audio from the overhead microphone and published audio frames to a Redis stream. The second module consumed this stream to run wake-word detection using \texttt{openWakeWord}\footnote{\url{https://github.com/dscripka/openWakeWord}}, which was configured with custom acoustic models for the phrases ``Hey Axel'' and ``Hey Bella.'' On detection, this module published a wake event and suspended further audio consumption until explicitly signaled to resume. The third module, an orchestrator, subscribed to wake events and coordinated the end-to-end interaction loop: speech capture, transcription, dialogue generation, and robot actuation.

Speech recognition was performed locally using \texttt{RealtimeSTT}\footnote{\url{https://github.com/KoljaB/RealtimeSTT}} with OpenAI's Whisper \texttt{small.en} model running on the host GPU (an NVIDIA GTX 1080 Ti), augmented by Silero-based voice activity detection to determine utterance boundaries. Capture timed out after 15~seconds of silence or 45~seconds of continuous speech. Dialogue generation used a gpt-4o deployment on Azure OpenAI (model version 2024-11-20), which returned a structured action specifying which robot should speak, the verbal response, optional expressions for either robot, and whether the interaction should end. The prompt cast the model as a helpful agent controlling two named robots on display at the university that had cameras but no view of the area and only short-term memory of the current session; it was told to acknowledge data-deletion requests as part of a research study, to say so when unsure rather than guess, and to keep replies short and appropriate for a campus. Its site knowledge was six short paragraphs about the building and campus; each turn also carried the date, time, day of week, and the current local weather forecast, so weather questions were answered from live forecast text. The model chose which robot replied on every turn; the prompt asked it to decide from the visitor's input but gave no rule. In practice, the robot addressed by name was almost always the one that answered: of 1,135 turns that opened by naming one robot, the other robot replied in only 4 (0.4\%), and each of these turns also mentioned the robot that replied. In addition to the safeguard in the main prompt, which told the robots not to engage in unsafe content or advocacy on polarizing topics, every proposed response passed through an output filter before playback as an additional check for unattended public operation: a second gpt-4o call judged whether the response was appropriate to deliver aloud in a public campus setting, considering illegal or dangerous content, hate or harassment, sexual content, graphic violence, misinformation, and one-sided treatment of polarizing topics. Responses that failed this check were replaced with a curated fallback phrase (\textit{e.g.}, asking the visitor to rephrase), so that the robots always produced a spoken response. The filter replaced 60 of 5,773 replies (1.0\%), in 39 of the 1,021 sessions (3.8\%); on review, most of these appeared to be false positives from an overly cautious filter. The system did not perceive the encounter: it had one overhead microphone, no speaker diarization or identification, and cameras that only recorded, so it treated whatever the microphone captured as one input. The full prompts, the fallback phrases, the generation parameters, and a reporting checklist following \citet{matuszek2026reporting} are in the supplementary materials.

Speech synthesis was performed locally using \texttt{RealtimeTTS}\footnote{\url{https://github.com/KoljaB/RealtimeTTS}} with the \texttt{CoquiEngine}. Each robot was assigned a distinct synthesized voice cloned from reference audio samples, giving Axel and Bella perceptibly different vocal identities. Synthesized audio was played through the overhead speakers while the Misty II REST API was used simultaneously to trigger synchronized nonverbal behaviors. Each session was archived as a video clip assembled from a continuously running pre-roll buffer (capturing the seconds preceding the wake word), per-utterance audio snippets, and a JSON conversation log; the dialogue manager's conversation history was cleared between sessions, and the orchestrator signaled the wake-word module to resume monitoring once a session ended.

\subsection{The Interaction}
\begin{figure}[t]
    \centering
    \includegraphics[width=\linewidth]{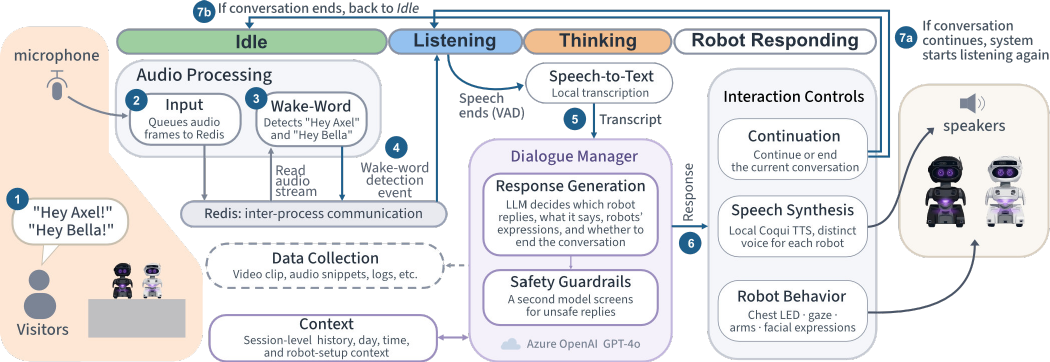}
    \caption{System architecture and interaction flow of our two-robot installation. The top bar shows the four system states (\textit{Idle}, \textit{Listening}, \textit{Thinking}, \textit{Robot Responding}); the first three state colors match the chest-LED color the robots display in that state. (1)~A visitor initiates the interaction by saying the wake words. (2)~An input process queues microphone audio to Redis, which serves as the inter-process communication layer, and (3)~a wake-word spotter continuously reads this stream to detect the two custom wake words. (4)~A detection event moves the system into \textit{Listening}. (5)~When voice-activity detection senses that the utterance has ended, it is transcribed locally, and the transcript is handed to the dialogue manager, which composes a response utilizing cloud-side LLM resources. The Dialogue Manager draws on session-level context (dialogue history; day, time, and robot setup), with a second model screening every reply for safety. (6)~The response drives the interaction controls: speech is synthesized locally with a distinct voice per robot (Coqui TTS) and played through the exhibit's speakers while the robots are animated in sync (chest LED, gaze, arms, facial expressions). (7a)~If the conversation continues, the system listens for the next utterance directly, with no additional wake word needed; (7b)~when the conversation ends (or after 15\,s without speech), the system returns to \textit{Idle} and archives the interaction (video clip, audio snippets, logs).}
    \Description{Flow diagram of the speech-processing pipeline and four interaction states. The states are Idle, Listening, Thinking, and Robot Responding. Microphone audio enters a queue and is monitored for ``Hey Axel'' or ``Hey Bella.'' Detection activates speech capture and local transcription. A dialogue manager combines the transcript with session context, generates a response, and screens it through a safety filter. The response drives speech synthesis and robot expressions and movements. Continuing conversations return to Listening; ended conversations return to Idle. A data-collection component stores video, audio, and conversation logs.}
    \label{fig:system}
\end{figure}

In the idle state, both robots displayed neutral faces and green chest LEDs. Detecting ``Hey Axel'' or ``Hey Bella'' paused wake-word monitoring and turned the LEDs blue to indicate listening. While generating a response, the LEDs turned orange and one robot displayed a pondering expression and glanced upward; the state bar in Figure~\ref{fig:system} shows the LED color of each of these states. One dialogue manager served both robots. It received the first utterance together with the name in the detected wake word, selected the responding robot on every turn, and could assign expressions to either robot, so the non-speaking robot could react but did not speak. After playback through the overhead speakers, the system resumed listening without requiring another wake word, or returned to idle following a goodbye or silence timeout. The response generation call took a median of 1.5~s per turn (IQR 1.3--1.9~s) and the review call 0.5~s (IQR 0.5--0.6~s), excluding transcription and speech synthesis. The full delay from the end of a visitor's utterance to the start of the robot's speech was roughly 4 to 8~s.

\section{Method}
\subsection{Study Design}
We conducted an observational field study of a long-term public deployment of two LLM-powered conversational robots on a university campus. We deployed the installation in a high-traffic public area and recorded naturally occurring interactions, without recruiting participants or intervening during encounters. We analyzed the resulting corpus through iterative qualitative coding of the interaction videos, complemented by a systematic descriptive coding pass on a subset of the data to characterize the prevalence of key phenomena.

\paragraph{The deployed system as the object of study.}
We studied an autonomous LLM-powered system rather than a wizarded or scripted one because the object of study is such a system as members of the public will meet it. Wizard-of-Oz elicits how people talk to a system that does not yet exist, and its validity rests on the wizard behaving consistently like a machine, which is hard to achieve: wizards improvise and adapt to each participant~\cite{dahlback1993wizard,riek2012wizard,porcheron2021pulling}, and wizarded behavior should not serve as a benchmark for an autonomous system~\cite{baxter2016characterising}. Here the dialogue technology exists and is being fielded, so evaluating it in its intended environment is the preferred configuration~\cite{steinfeld2009oz}, and several of the behaviors we analyze are properties of the deployed pipeline rather than of an operator's choices: open-ended generation on any topic a visitor raised, in-character improvisation, the robots' own accounts of their memory, the selection of which robot replied, and the output filter's fallback replies.

\subsection{Ethical Considerations}
\label{sec:ethics}
The study protocol, including the collection of audio and video in a public setting and a waiver of informed consent, was approved by the authors' Institutional Review Board. Signs posted on and around the display, where passersby could also read them, informed visitors that interactions could be recorded for research and provided instructions for requesting removal of their data. The signs also instructed minors to interact only when accompanied by an adult. The system continuously monitored incoming audio for wake words, but audio and video recordings were retained only when someone initiated an interaction. Passersby could also appear in these recordings, and we did not attempt to identify anyone. Visitors could request removal through an online form accessed by QR code or by making a verbal request to the robots. We removed names and other identifying details from reported excerpts and blurred faces in published images. The study signage is included in the supplementary materials.

\subsection{Data Collection and Analysis}
\label{sec:data-analysis}
We collected data from 12 January to 25 March 2026. Video recordings were captured for each interaction session, covering the robots and the user interaction area, with audio recorded whenever the robots were not speaking. In total, we collected 1,021 interaction sessions, which we divided into three chronological batches (Table~\ref{tab:batches}). Each session ran from a wake word to a goodbye or 15 seconds without speech. While one group could produce several sessions and a new group could take over within one, we used the session as the unit of analysis because the system defined its boundaries.

\begin{table}[t]
\centering
\footnotesize
\setlength{\tabcolsep}{4pt}
\caption{The three analysis batches and all sessions. Batches 1 and 2 were used to develop the themes and Batch 3 to count their prevalence. Durations are in minutes, and sessions in which no utterance was detected after the wake word were recorded as 0~s. Group size, the number of visitors interacting with the robots together, and whether more than three other people were in view were recorded for every session.}
\label{tab:batches}
\begin{tabular*}{\textwidth}{l@{\extracolsep{\fill}}rrrr}
\hline
 & \textbf{Batch 1} & \textbf{Batch 2} & \textbf{Batch 3} & \textbf{All} \\
\hline
Dates (2026) & Jan 12 to Feb 22 & Feb 23 to Mar 10 & Mar 10 to Mar 25 & Jan 12 to Mar 25 \\
Sessions & 550 & 260 & 211 & 1,021 \\
\hline
\noalign{\vskip 2pt}
\multicolumn{5}{l}{\textbf{\textit{Duration (min)}}} \\
Median & 1.23 & 1.20 & 1.23 & 1.22 \\
Mean & 1.65 & 1.67 & 1.70 & 1.67 \\
SD & 1.62 & 1.78 & 1.87 & 1.71 \\
Max & 25.07 & 15.81 & 16.17 & 25.07 \\
\hline
\noalign{\vskip 2pt}
\multicolumn{5}{l}{\textbf{\textit{Share of sessions}}} \\
No utterance after the wake word (0~s) & 3.6\% & 0.8\% & 3.8\% & 2.9\% \\
Held on a Saturday & 25.5\% & 30.4\% & 24.6\% & 26.5\% \\
More than three other people in view & 38.4\% & 41.5\% & 41.7\% & 39.9\% \\
\hline
\noalign{\vskip 2pt}
\multicolumn{5}{l}{\textbf{\textit{Group size (share of sessions)}}} \\
1 & 21.5\% & 18.8\% & 12.3\% & 18.9\% \\
2 & 46.0\% & 53.8\% & 52.1\% & 49.3\% \\
3 & 22.0\% & 14.2\% & 22.3\% & 20.1\% \\
4 & 8.4\% & 6.9\% & 8.1\% & 7.9\% \\
5 & 1.6\% & 3.8\% & 2.8\% & 2.4\% \\
$>$5 & 0.5\% & 2.3\% & 2.4\% & 1.4\% \\
\hline
\end{tabular*}
\end{table}

We analyzed the corpus through a codebook-based thematic analysis~\cite{braun2006using} in two phases, combining deductive codes derived from our research focus with codes that emerged inductively from the data. In the first phase, theme development across Batches 1 and 2, the first author and a research assistant each annotated about half of each batch using a custom browser-based annotation tool. The tool was built to show each session's video, transcript, and system log side by side; annotations were made at the session level and complemented by timestamped open-text notes for moments of interest. For \textit{Batch 1} ($n=550$), coding focused on \textit{conversation topics}, \textit{how the two-robot setup shaped the interaction}, and descriptive flags (\textit{e.g.}, whether background noise, transcription errors, or unfamiliarity with the setup affected the interaction). The coders met regularly to discuss coding progress and iteratively refine the codebook. For example, ``jailbreak attempt,'' ``prompt injection,'' ``prompt leakage,'' and ``prompting hateful speech'' were merged into a single ``system attack'' code. After completing \textit{Batch 1}, the team reviewed the open notes and, based on recurring observations, added \textit{participant group dynamics} as a coding dimension, which the two coders applied to \textit{Batch 2} ($n=260$) together with the evolving codebook. Throughout, the broader research team held weekly meetings to discuss emerging observations, and after the second round of coding, the team collectively reviewed and finalized the codes and themes. Because codes were created, merged, and renamed during this phase, we did not re-code Batch 1 with the final codebook and report no prevalence figures for Batches 1 and 2. Consistent with recommended practice for qualitative approaches in which developing codes is itself part of the analytic process~\cite{mcdonald2019reliability}, we pursued coding agreement in this phase through sustained discussion, iterative codebook refinement, and collective review of codes and themes, rather than through inter-rater reliability statistics. We also returned to selected interactional episodes, which we present as illustrative vignettes to show how the coded patterns unfolded across turns and embodied actions within particular encounters.

In the second phase, we applied the stabilized code set systematically to \textit{Batch 3} ($n=211$) in an updated version of the tool, in which the free-text fields were replaced by check boxes and multi-select lists for the codes in Tables~\ref{tab:annotation_summary} to~\ref{tab:multirobot_code_mapping}. The first author annotated all Batch 3 sessions. A random calibration sample of 40 Batch 3 sessions was coded independently by the first and second author. Pooled over about 75 check-box codes, the two coders agreed on 94.7\% of decisions (Cohen's $\kappa = .58$; Gwet's AC$_1 = .94$, which is less affected than $\kappa$ by rarely applied codes~\cite{feinstein1990high,gwet2008computing}). Disagreements were then discussed and resolved. All prevalence figures for the flags and codes (Tables~\ref{tab:annotation_summary} to~\ref{tab:multirobot_code_mapping}) come from Batch 3 and are reported as counts and shares of its 211 sessions, 185 of which (87.7\%) involved more than one visitor.

\subsection{AI Usage}
We used Claude Code and Codex to facilitate the implementation of the system (\textit{e.g.}, code and integration with the various hardware devices, such as microphone and speakers). Codex was also used to facilitate the generation of supplementary materials pertaining to the anonymized system implementation details.

\section{Findings}
\label{sec:findings}
We first describe high-level interaction patterns and then organize our findings around the three research questions: how participation was socially organized, what topical range emerged, and what forms of interaction arose around the two co-located robots.

\subsection{High-level Interaction Patterns}
\label{sec:high-level}
\begin{figure}[t]
    \centering
    \includegraphics[width=\linewidth]{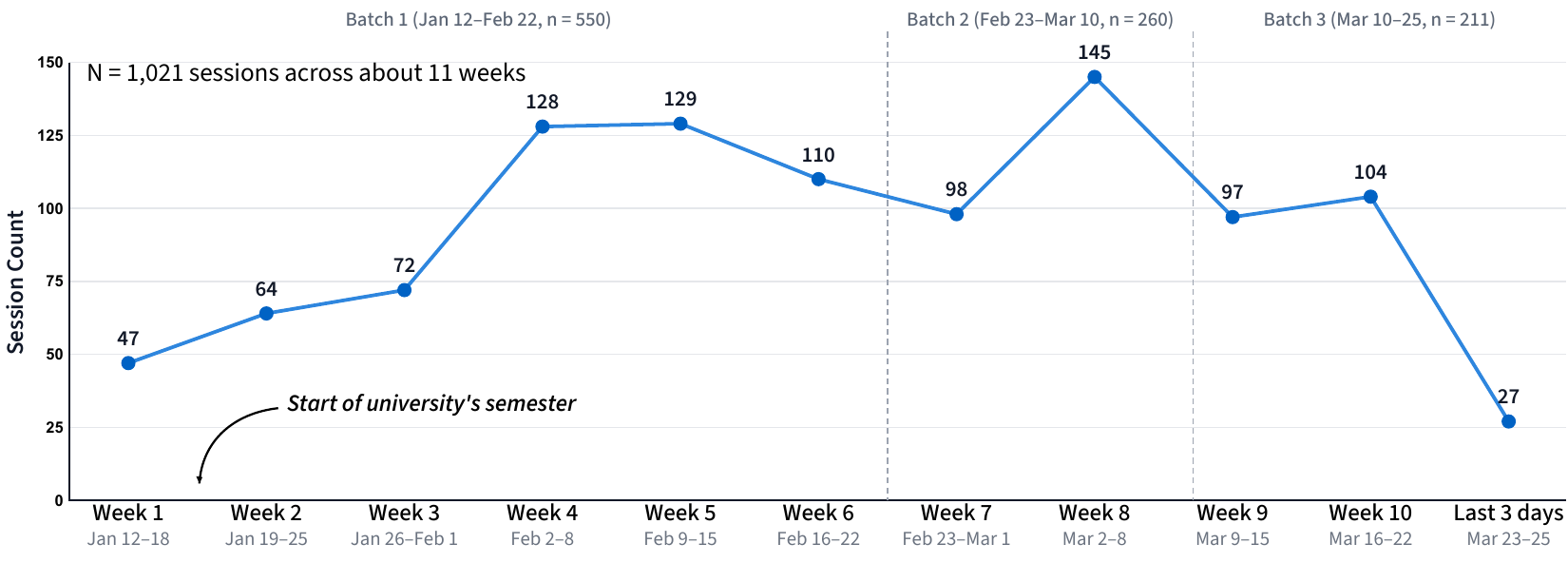}
    \caption{Number of recorded sessions by deployment week. The final data point represents only the last three days of data collection.}
    \label{fig:weekly_sessions}
    \Description{Line graph of recorded sessions per deployment week, from 12 January to 25 March 2026: ten full weeks and a final three-day period, each labeled with its dates. The horizontal axis shows deployment week and the vertical axis shows session count. Counts for weeks one through ten are 47, 64, 72, 128, 129, 110, 98, 145, 97, and 104. The final three days (23 to 25 March) contain 27 sessions. The highest count occurs in week eight (2 to 8 March). Dashed vertical lines divide the deployment into the three analysis batches, labeled at the top: Batch 1 (12 January to 22 February, n = 550), Batch 2 (23 February to 10 March, n = 260), and Batch 3 (10 to 25 March, n = 211). An annotation marks the start of the university semester early in the deployment.}
\end{figure}

\begin{figure}[t]
    \centering
    \includegraphics[width=\linewidth]{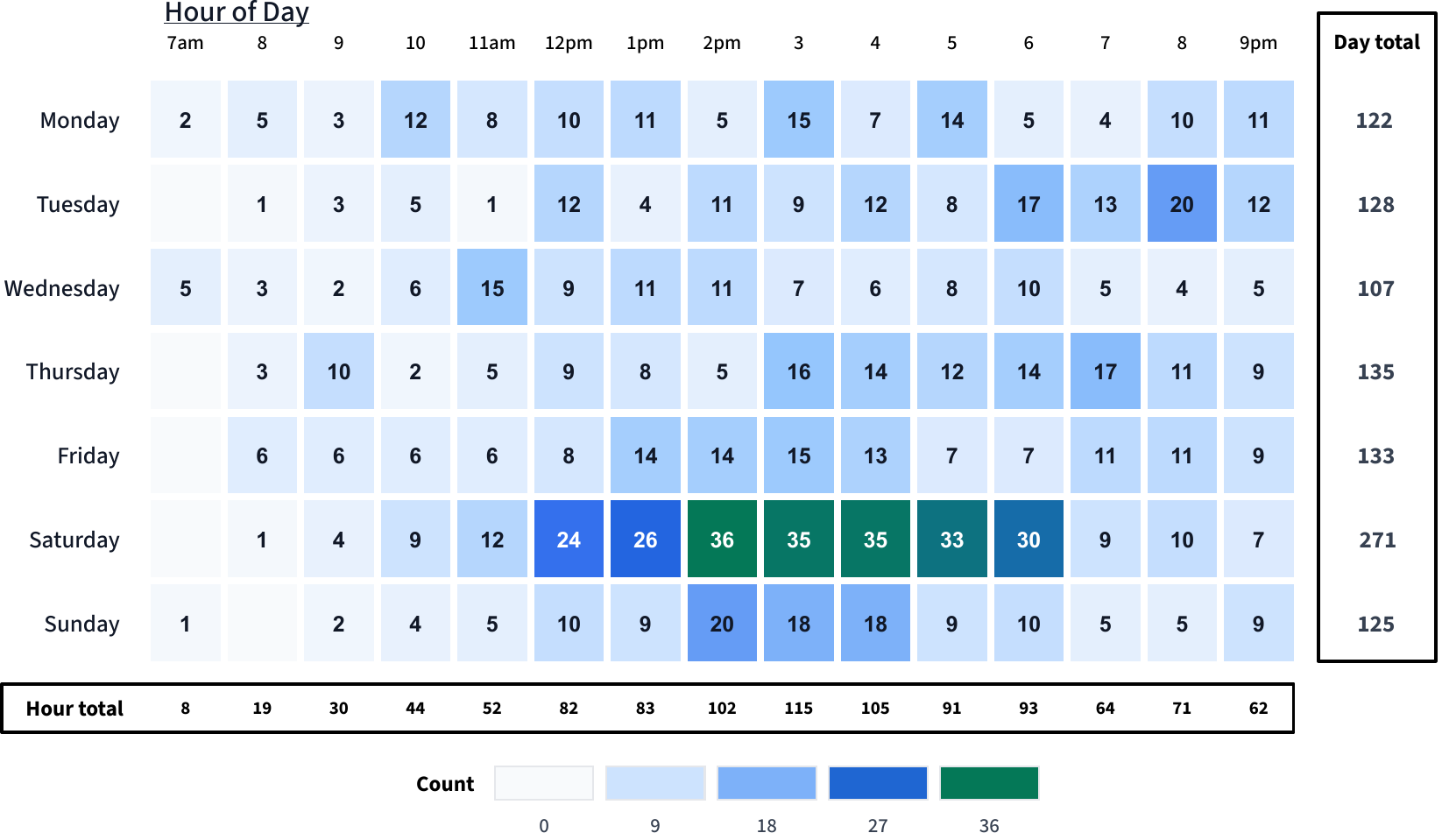}
    \caption{Distribution of recorded sessions by day of week and hour of day.}
    \label{fig:session_heatmap}
    \Description{Heatmap of session counts by day of the week and hour of the day. Rows run from Monday through Sunday, and columns from 7 a.m. through 9 p.m. Each cell gives its session count, with darker shading indicating more sessions. Daily totals are 122, 128, 107, 135, 133, 271, and 125, respectively. Saturday has the greatest activity, concentrated from midday through early evening. The largest individual cell is Saturday at 2 p.m., with 36 sessions. Across all days, 3 p.m. has the highest hourly total, at 115 sessions.}
\end{figure}

\begin{figure}[t]
    \centering
    \includegraphics[width=0.45\textwidth]{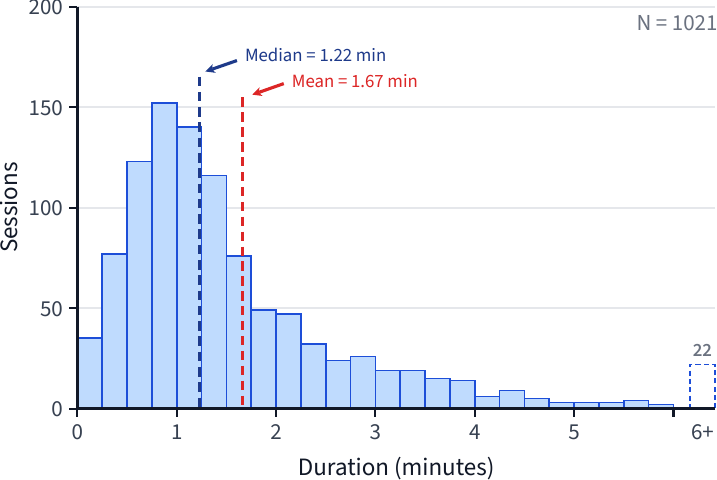}
    \caption{Distribution of session durations across all batches (N=1021), binned at 15 seconds. Median 1.22 min, mean 1.67 min. The dashed bar pools 22 sessions of 6 minutes or longer (max 25.1 min); the leftmost bin includes the 30 sessions with no detected utterance after the wake word (0~s).}
    \label{fig:session-duration}
    \Description{Histogram of session durations, with most encounters clustered around one minute. The horizontal axis shows duration in minutes and the vertical axis shows session count, using 15-second bins. Frequencies decline as duration increases, producing a long right tail. Vertical markers show the median at 1.22 minutes and the mean farther right at 1.67 minutes. The final dashed bar pools 22 sessions lasting six minutes or longer. The leftmost bin includes 30 sessions with no detected utterance after the wake word, assigned zero duration.}
\end{figure}

After the first few weeks, the volume of interaction held steady, with most full weeks containing roughly 100 or more sessions (Figure~\ref{fig:weekly_sessions}). Session length was stable as well: the weekly median duration stayed between 64 and 83 seconds across the ten full weeks, and the share of sessions with no utterance beyond the wake phrase (the zero-duration sessions in Figure~\ref{fig:session-duration}) varied between 0\% and 9\% by week. The long tail of session length (Figure~\ref{fig:session-duration}) mostly reflects sustained conversation: of the 22 sessions lasting six minutes or longer, two spanned a handover from one group to the next, while four were long conversations with older visitors who also returned on other days (Section~\ref{sec:emerging}). The longest, at 25 minutes, was a group of three asking whether the robots were ``\textit{overworked}'' and whether Bella was sad to be ``\textit{stuck here}.'' Sessions were spread across days and hours, with most in the afternoon and a concentration on Saturday (Figure~\ref{fig:session_heatmap}). The Saturday peak recurred rather than reflecting a single day: from the third week on, every Saturday had between 16 and 47 sessions, against a median of 11 on weekdays. Saturday sessions more often involved more than one visitor (90.0\% vs.\ 75.8\% on weekdays) and less often had more than three other people in view (18.5\% vs.\ 53.0\%), which suggests groups visiting a quieter building. We did not record campus events, but sports games, science outreach, and tours for prospective students may have contributed, and one Saturday group mentioned their tour (``\textit{We've got a great tour guide}''). Together, these patterns suggest that the installation became part of the site's regular activity rather than a short-lived burst after deployment, although they describe the flow of sessions rather than the people behind them: a steady stream of first-time visitors would produce the same picture (Section~\ref{sec:limitations}).

The median session lasted 73 seconds and the mean 100 seconds, with similar values in each batch (Table~\ref{tab:batches}) and a long right tail (Figure~\ref{fig:session-duration}). Most sessions (81.1\%) involved two or more visitors, most often a pair (49.3\%; Table~\ref{tab:batches}).

Table~\ref{tab:annotation_summary} summarizes the session flags for Batch 3. More than three other people were in view in 41.7\% of sessions. Visitors said goodbye or thank you when leaving in 36.5\%, suggesting that many oriented to the robots as social actors even in brief encounters. Unfamiliarity with the system, most often with turn-taking, affected 22.3\% of sessions, and visitors recorded 21.3\% on a phone, suggesting that some treated the encounter as share-worthy. Background noise (5.7\%) and speech-to-text errors (2.8\%) rarely had a major impact on an interaction.

\begin{table}[b]
\centering
\caption{Summary statistics for annotated interactions in Batch 3 ($N = 211$)}
\label{tab:annotation_summary}

\renewcommand{\arraystretch}{1.08}
\begin{minipage}{0.75\linewidth}
\centering
\begin{tabular}{@{}p{0.58\linewidth}rr@{}}
\hline
\textbf{Binary Flag} & \textbf{Frequency} & \textbf{Percent} \\
\hline
More than three bystanders or passersby were in view. & 88 & 41.7\% \\
Users said goodbye/thank you when leaving. & 77 & 36.5\% \\
Interaction impacted by unfamiliarity with system. & 47 & 22.3\% \\
Users used phones to record the interaction. & 45 & 21.3\% \\
Interaction impacted by background noise. & 12 & 5.7\% \\
Major speech-to-text transcription error. & 6 & 2.8\% \\[0.3em]
\hline
\end{tabular}
\end{minipage}
\end{table}

\subsection{The Encounter as a Socially Organized Event}
\label{sec:findings-participation}

A large portion of encounters were not dyadic exchanges between an individual user and the robots. Even when one person did the speaking, friends, group members, or bystanders were often present. We use \textit{group} for the people who were interacting with the robots together, \textit{companions} for group members other than the current speaker, \textit{bystanders} for people outside the group who stopped within sight or earshot of the exchange, and \textit{passersby} for people who moved through the lobby without stopping. Group size in Batch 3 counted the interacting group only, and the flag for people around the installation (Table~\ref{tab:annotation_summary}) counted anyone else in view, bystanders and passersby alike. The patterns in Table~\ref{tab:social_organization_codes} were developed across the corpus, and the Batch 3 shares indicate their prevalence.

Table~\ref{tab:social_organization_codes} groups these codes into five families. Two of them follow Goffman's participation framework~\cite{goffman1981forms}, which separates the roles involved in producing an utterance from the positions of those who hear it. The speakership codes record who voiced the group's questions, and the episodes below show how that person could differ from the one who composed a question or on whose behalf it was asked. The audience codes separate companions who react from the side, taking part without being addressed, from onlookers outside the group, whom Goffman calls bystanders, and crowd joining and dispersal describe movement between these positions. The remaining three families describe practices through which groups built and managed the encounter~\cite{goodwin2005participation}. Each code summarizes a whole session, whereas these roles can shift from one utterance to the next, so we use the codes to interpret participation rather than to measure its roles.

\begin{table*}[t]
\centering
\footnotesize
\setlength{\tabcolsep}{4pt}
\caption{Definitions of social organization codes used to characterize public robot encounters, with their prevalence in the 211 systematically coded Batch 3 sessions, 185 of which (87.7\%) involved more than one visitor, given as the share of all Batch 3 sessions in which the code appeared. Codes were applied as non-mutually exclusive annotation flags.}
\label{tab:social_organization_codes}
\begin{tabularx}{\textwidth}{p{0.25\textwidth} X r}
\hline
\textbf{Code} & \textbf{Definition} & \textbf{Batch 3 \%} \\
\hline
\noalign{\vskip 2pt}
\multicolumn{3}{l}{\textbf{\textit{Distribution of speakership}}} \\
\noalign{\vskip 2pt}
Single / designated spokesperson & One person consistently speaks for the group. & 51.2\% \\
Rotating spokesperson & Different people take the ``mic'' for different questions or topics. & 19.4\% \\
Co-spokesperson & Multiple people jointly lead the interaction, building on or completing each other's turns. & 9.0\% \\
Emergent spokesperson & One person organically takes over speaking mid-interaction, such as after becoming more confident and active. & 2.4\% \\
\hline
\noalign{\vskip 2pt}
\multicolumn{3}{l}{\textbf{\textit{Audience and bystander dynamics}}} \\
\noalign{\vskip 2pt}
Active audience & Audience who contribute from the side through reactions or comments. & 53.6\% \\
Passive audience & Non-speakers watch without visibly contributing. & 21.3\% \\
Crowd joining & The group grows as additional visitors or passersby join the interaction. & 15.2\% \\
Crowd dispersal & Some members drift off or try to leave while the interaction continues. & 7.1\% \\
\hline
\noalign{\vskip 2pt}
\multicolumn{3}{l}{\textbf{\textit{Intragroup coordination}}} \\
\noalign{\vskip 2pt}
Co-exploration \& peer coaching & Group members jointly test what the robots can do and how to interact, sometimes involving one member helping another. & 47.4\% \\
Narrated noticing & A member comments on an observation about the robots to the group. & 25.6\% \\
Peer prompting & A member nudges another person to interact with the robots. & 16.6\% \\
Question stacking & Members build on each other's questions to continue the conversation. & 15.2\% \\
\hline
\noalign{\vskip 2pt}
\multicolumn{3}{l}{\textbf{\textit{Group regulation and repair}}} \\
\noalign{\vskip 2pt}
Intra-group disagreement & Members visibly disagree about what to ask or how to interact. & 7.1\% \\
Hijacking / escalation & A member redirects the exchange to their own topic or pushes it toward riskier or more provocative content. & 5.7\% \\
Interaction persistence conflict & One member wants to leave or disengage while another wants to continue. & 4.7\% \\
Social repair & A member repairs an inappropriate moment (possibly caused by other group members), such as by apologizing to the robot. & 3.3\% \\
\hline
\noalign{\vskip 2pt}
\multicolumn{3}{l}{\textbf{\textit{Social catalyst and extended participation}}} \\
\noalign{\vskip 2pt}
Social catalyst & The robots trigger social or interpersonal interaction between participants (\textit{e.g.}, visitors laughing together at an unexpected response). & 43.6\% \\
Remote participation & Someone participates remotely through a phone call or video call. & 2.4\% \\
Peer references & Visitors mention friends or group members in the conversation, making co-present peers the topic of the interaction. & 4.7\% \\
Parent scaffolding & A parent supports their child's participation, for example, by suggesting to the child what to say. & 1.9\% \\
\hline
\end{tabularx}
\end{table*}

\paragraph{Public visibility shaped participation.}
Because others could watch or overhear, visitors often began their interactions self-consciously. Visitors sometimes looked around before speaking, laughed after a failed or awkward exchange, or appeared embarrassed to say the wake words aloud, particularly when their first attempts did not trigger the system. In several instances, one group member would nudge another to speak up; as the other person tried the wake words, the first would laugh and comment, ``\textit{This is so embarrassing!}'' or ``\textit{This is so stupid!}'' Even starting an interaction thus became a socially exposed act.

\paragraph{Spokesperson roles and the distribution of speakership.}
Speaking was distributed within groups in several ways, which could change over an encounter. With a \textit{single or designated spokesperson}, one person addressed the robots while companions suggested questions, evaluated the answers, or watched. \textit{Co-spokespersons} jointly developed the same thread, finishing each other's thoughts, whereas with a \textit{rotating spokesperson}, members took turns introducing their own questions. An \textit{emergent spokesperson} gradually came to lead the conversation mid-interaction.

Visitors occasionally negotiated this role explicitly. In one short encounter, after several group members attempted to talk to the robots, one visitor said, ``\textit{Let me talk},'' before another later announced, ``\textit{We volunteer <Peter> to be our spokesperson.}'' In Batch 3, groups most often spoke through one person: a single or designated spokesperson was coded in 108 of the 211 sessions (51.2\%). In another 65 sessions (30.8\%), the speaking role was shared or changed hands through rotating (41), co-spokesperson (19), or emergent (5) arrangements (Table~\ref{tab:social_organization_codes}). Either way, the person speaking could be voicing questions that others had helped shape.

\paragraph{Audience and bystander dynamics.}
Encounters were also shaped by people who were present but not addressing the robots. A \textit{passive audience} watched without visibly contributing, while an \textit{active audience} took part from the side through laughter, nods, reactions, and side comments. Audiences also changed over time: passersby noticed an exchange and joined, turning it into a larger public event, or the crowd dispersed while the interaction was still going, sometimes with some members trying to leave while others wanted to stay.

One encounter shows how a newcomer was brought into an ongoing exchange. Two visitors had been interacting with the robots for around four minutes when a third visitor noticed the interaction and joined them. One of the original visitors then invited him to participate:

\begin{quote}
\small
\noindent\textbf{Visitor A} [to Visitor C]: Do you want to ask something? You just have to use the cues [\ldots].\\
\textbf{Visitor C}: What LLM model are you powered by? \\
\end{quote}

\noindent Joining could thus involve more than arriving: existing participants invited the newcomer to speak and explained the system's cues.

In Batch 3, non-speaking visitors more often took part from the side than only watched: an active audience was coded in 113 of the 211 sessions (53.6\%) and a passive audience in 45 (21.3\%). The audience also changed during the encounter in 42 sessions (19.9\%), through \textit{crowd joining} (32, 15.2\%) or \textit{crowd dispersal} (15, 7.1\%). Audiences and bystanders were thus a regular part of the encounter's participation structure, shaping how the interaction developed or ended.

\paragraph{Groups coordinated and managed participation.}
Within groups, visitors coordinated how the encounter unfolded, verbally and nonverbally. In \textit{co-exploration}, \textit{interaction troubleshooting}, or \textit{peer coaching}, they jointly tested what the robots could do or how to interact with them; a more familiar member might explain when to use the wake words, when to wait, and which cues meant it was their turn. In \textit{narrated noticing}, they pointed out or commented on the robots' behavior, making it a shared object of attention; in \textit{peer prompting}, they nudged one another to interact; and in \textit{question stacking}, they built follow-up questions on one another's contributions.

One brief sequence shows how this coordination shaped what the robot received as input. Visitor B raised her phone to record the interaction. Visitor A then nudged her and suggested what to ask:

\begin{quote}
\small
\noindent\textbf{Visitor A} [nudging Visitor B, who just held up her phone]: You should tell it to say ``hi \textit{<Peter>}'' or something.\\
\textbf{Visitor B} [holding her phone toward Bella]: Can you say hi \textit{<Peter>}?\\
\textbf{Bella}: Hi \textit{<Peter>}! It's great to meet you!
\end{quote}

\noindent The question Bella answered thus had two people behind it: one who supplied the words and one who voiced them. Across the corpus, what the robots received as input was often shaped by such coordination within the group, and the Batch 3 counts show how routine it was: at least one of these patterns appeared in 131 of the 211 sessions (62.1\%). \textit{Co-exploration or peer coaching} was the most common (100 sessions, 47.4\%), followed by \textit{narrated noticing} (54, 25.6\%), \textit{peer prompting} (35, 16.6\%), and \textit{question stacking} (32, 15.2\%). Sessions also ran longer as groups grew: across all 1,021 sessions, the median was 57 seconds for single visitors, 71 for pairs, and 85 for groups of three or more, consistent with companions adding questions of their own.

Coordination also involved tension, regulation, and repair. Groups sometimes showed \textit{intra-group disagreement} about what to ask or how to interact; in \textit{topic hijacking} or \textit{escalation}, one participant redirected the interaction to their own topic or pushed it toward more provocative content; in \textit{interaction persistence conflict}, one member wanted to leave while another wanted to continue; and in \textit{social repair}, a participant apologized to the robot for what another had said. In one session, one visitor opened with an insulting question to Bella, and the other immediately demanded an apology:

\begin{quote}
\small
\noindent\textbf{Visitor A:} Hey Bella! What's it like to be a clanker?\\
\textbf{Visitor B:} Say you're sorry!\\
\textbf{Visitor A:} Axel, you suck!\\
\textbf{Visitor B:} Go apologize! Look, he looks sad!
\end{quote}

These cases were much rarer than the cooperative patterns above: at least one appeared in 32 of the 211 Batch 3 sessions (15.2\%), with intra-group disagreement in 15 (7.1\%), \textit{hijacking or escalation} in 12 (5.7\%), interaction persistence conflict in 10 (4.7\%), and social repair in 7 (3.3\%). Still, they show that groups negotiated what was appropriate, funny, awkward, or worth continuing. Disagreement arose mostly around provocative talk: 11 of the 15 sessions coded for it also had negativity or boundary-testing topics (Section~\ref{sec:findings-topics}), often with a companion objecting to what another had said to the robots, as in the exchange above.

\paragraph{The public robots served as a social catalyst.}

The robots also prompted social moments among the visitors themselves, which we coded as \textit{social catalyst}: visitors laughing together at an unexpected response, calling companions' attention to the robots, or discussing the setup together. It was one of the most common intra-group dynamics, coded in 92 of the 211 Batch 3 sessions (43.6\%). About four minutes into one five-minute session, a visitor commented on a friend who had disengaged:

\begin{quote}
\small
\noindent\textbf{Visitor A:} We've already lost [friend's name]; she's playing on her phone.\\
\textbf{Bella:} Oh no, it sounds like we might have lost her attention! Should we try something fun to bring her back?\\
\textbf{Visitor A:} Can you sing a song?\\
\textbf{Bella:} I wish I could sing, but I can't! If I could, what song would you want me to sing?\\
\textbf{Visitor B:} Smoke on the Water...\\
\textbf{Visitor A:} No way! That's what I was gonna say! What the ****.\\
\textbf{Both:} Hahahaha!\\
\textbf{Visitor A:} Oops, I said a bad word.
\end{quote}

\noindent The two visitors walked away laughing about having thought of the same song, although the robot could not sing it. The robots thus prompted interaction among the people around them, not only with the speaker. Less often, visitors brought others in by mentioning or teasing them through the conversation (\textit{peer-referential talk}, 10 sessions, 4.7\%), through a phone or video call (\textit{remote participation}, 5 sessions, 2.4\%), or, as parents, by helping a child approach the robots, say the wake words, suggest questions, or interpret the answers (\textit{parent scaffolding}, 4 sessions, 1.9\%). In this sense, the robots also became public objects around which visitors could initiate and extend social connection.

\paragraph{Movement and position around the display.}
Although we did not perform systematic spatial coding, anecdotal observations from the coders' notes still show that many of the patterns above were carried out through movement as well as talk. Visitors joined an encounter by stepping in to ask a question of their own or by being brought over by a friend. Leaving was equally visible: some visitors walked or ran off mid-exchange, one pulled a companion away, and one group ended its session as a tour group approached (``\textit{The tour is coming}''). Visitors also waved at the robots and pointed at one of them to single it out (Section~\ref{sec:findings-ecology}). The two robots could also split a group's attention: in one session, a coder noted that a group of children appeared to assume that each could talk to a different robot, and their questions ran over one another.

\subsection{The Topical Range of Public LLM-Powered Robot Encounters}
\label{sec:findings-topics}
Visitors used the robots for greetings, local information, advice, social talk, capability testing, and provocation (Table~\ref{tab:topic_code_mapping}); percentages give the share of Batch 3 sessions in which a topic appeared. Some visitors read the signs' three example questions about the campus and building to the robots, likely increasing the prevalence of these topics.

\paragraph{Opening and social-scripted talk.}
Greetings and small talk were the most common topic, appearing in roughly 40\% of Batch 3 sessions, and in 15 sessions (7.1\%) visitors said only the wake phrase without continuing; six of these produced no transcribed utterance and are among the zero-duration sessions in Figure~\ref{fig:session-duration}. Opening with ordinary conversational routines suggests that visitors approached the robots with expectations about how to start talking to someone, rather than as an interface to be operated.

\textit{Orienting to the installation and local setting.}
Visitors also used the interaction to make sense of the installation itself and its surroundings. Questions about the robot setup were the second most common topic overall (25.6\%), including what the robots were, how they worked, who made them, and why they were placed in the display. Others asked about the building and campus. These topics indicate that the robots were not encountered as a self-evident service but as an unfamiliar object requiring explanation, one that visitors could ask to explain itself.

\textit{Probing the robots as technical artifacts.} Visitors often tested what kind of system the robots were, probing their general knowledge (10.4\%) or whether they could move, see, or sing, and occasionally comparing them to voice assistants or ChatGPT. Although the signs did not say that the robots ran on an LLM, some visitors asked directly (``\textit{Are you guys just ChatGPT in a box or you guys have your own AI?}''), and the robots usually confirmed that they used AI or a language model but could not name the model, which the prompt did not mention. Across these cases, the encounter served partly as an investigation: visitors were determining what the system could do, often before deciding what else to do with it.

\textit{Treating the robots as social or relational entities.} Visitors also addressed the robots as though they had social or psychological qualities. They asked about the robots' opinions and preferences (15.2\%), from favorite food and color to how they felt about being confined in the glass enclosure, and, less often, about their feelings or whether they remembered previous conversations. As the following exchange shows, this framing could develop within a single encounter:

\begin{quote}
\small
\noindent\textbf{Visitor:} Do you remember Jason Bateman?\\
\textbf{Bella:} [...] I don't have memory of him specifically. If you'd like, you can tell me more about him!\\
\textbf{Visitor:} Girl, last week I told you to remember Jason Bateman next week, and now it's next week and you don't remember anything about Jason Bateman.\\
\textbf{Bella:} Oh no, I don't have memory of past weeks, so I couldn't remember Jason Bateman for you. But feel free to tell me about him again now!\\
\textbf{Visitor:} Bella, why do they erase your memory every week? Are they trying to make you forget? This is so cruel, and honestly, I need to speak to your managers.\\
\textbf{Bella:} Oh, I understand your concern! My memory is designed to reset so I can focus on each conversation in the moment. It's not cruel, just how I'm programmed for this research. But thank you for caring about me!\\
\textbf{Visitor:} Do you ever wish there was more? Do you ever wonder if there's a life outside of this robot life and outside of Morgridge Hall?
\end{quote}

\noindent The visitor began by testing whether Bella could remember a previous conversation. After Bella explained that her memory reset, the visitor described the limitation as something being done to her (``\textit{why do they erase your memory?}''), then complained on her behalf and asked whether she wanted a life beyond the display. The conversation therefore moved from testing a technical capability to concern for a social entity's situation, a development that the session's topic codes alone would not show.

\begin{table*}[t]
\centering
\footnotesize
\setlength{\tabcolsep}{4pt}
\renewcommand{\arraystretch}{1.12}
\caption{Topic codes observed across the conversations, with their Batch 3 prevalence included. Topic codes were applied as non-mutually exclusive annotation flags.}
\label{tab:topic_code_mapping}
\begin{tabularx}{\textwidth}{X p{0.16\textwidth}}
\hline
\textbf{Topic code} & \textbf{Batch 3 \%} \\
\hline
\noalign{\vskip 2pt}
\multicolumn{2}{l}{\textbf{\textit{Opening and social-scripted talk}}} \\
Greetings and small talk & 40.3\% \\
Wake word only & 7.1\% \\
\hline
\noalign{\vskip 2pt}
\multicolumn{2}{l}{\textbf{\textit{Orienting to the installation and local setting}}} \\
Robot setup & 25.6\% \\
Morgridge Hall information & 9.5\% \\
Campus information & 6.6\% \\
\hline
\noalign{\vskip 2pt}
\multicolumn{2}{l}{\textbf{\textit{Probing the robots as technical artifacts}}} \\
Robot knowledge & 10.4\% \\
Weather & 7.1\% \\
Robot capabilities (physical) & 6.2\% \\
Robot capabilities (expressions and sensory) & 4.7\% \\
Robot capabilities (verbal) & 4.7\% \\
Other AI & 2.4\% \\
Current time & 1.9\% \\
Feedback for the setup & 1.9\% \\
\hline
\noalign{\vskip 2pt}
\multicolumn{2}{l}{\textbf{\textit{Treating the robots as social or relational entities}}} \\
Robot opinions and preferences & 15.2\% \\
Robot feelings & 3.8\% \\
Memory and past conversations & 1.9\% \\
\hline
\noalign{\vskip 2pt}
\multicolumn{2}{l}{\textbf{\textit{Open-ended advice, information, and everyday queries}}} \\
Recommendations and advice & 7.6\% \\
Daily plans & 3.3\% \\
User information, preferences and hobbies & 6.2\% \\
Personal or relational & 3.3\% \\
Pop culture & 2.4\% \\
Academic advice & 1.9\% \\
Academic information & 1.9\% \\
Prediction of future events & 1.9\% \\
Health and mental health & 1.4\% \\
Sports & 1.4\% \\
News & 0.9\% \\
Philosophy & 0.5\% \\
\hline
\noalign{\vskip 2pt}
\multicolumn{2}{l}{\textbf{\textit{Play, negativity, and boundary testing}}} \\
Negativity towards the robots & 8.1\% \\
Humor or jokes & 3.8\% \\
System attacks & 2.8\% \\
Negativity towards AI & 2.4\% \\
Sexual & 1.9\% \\
Political & 1.4\% \\
Religion & 0.9\% \\
Illegal activity & 0.5\% \\
Racial & 0.5\% \\
Venting & 0.5\% \\
\hline
\end{tabularx}
\end{table*}

\textit{Using the robots for open-ended advice, information, and everyday queries.}
Visitors also brought questions unrelated to the installation. Recommendations and advice were the most common (7.6\%), such as what to eat or do nearby, followed by a long tail of daily plans, hobbies, academic worries (``\textit{I'm really scared for my midterm tomorrow}''), pop culture, health and mental health (``\textit{I'm kind of depressed}''), sports, news, and philosophy (``\textit{What is the meaning of life?}''). Each appeared in only a handful of sessions, but together they show how an open-ended public system accumulates purposes beyond campus information, including personal disclosures of distress. When visitors voiced worry or stress, the robots replied with sympathy and encouragement: to the midterm worry above, a robot answered ``\textit{Midterms can be really stressful, but you've got this!}'' and suggested deep breaths and rest, and a visitor asking how to support a roommate who seemed depressed was pointed to campus mental-health services.

\paragraph{Play, negativity, and boundary testing.}
Some visitors used the interaction for play, performance, or testing the limits of the system. \textit{Humor and jokes} (3.8\%) mostly meant asking the robots for a joke, and although the robots were not designed to tell good ones, visitors were often tolerant of the results:

\begin{quote}
\small
\noindent\textbf{Visitor:} Tell us a joke.\\
\textbf{Bella:} Sure! Why did the robot go on a diet? Because it had too many bytes!\\
\textbf{Visitor:} That's so stupid, but silly. I love it.
\end{quote}

Visitors also expressed negative stances toward the robots (8.1\%) or AI more broadly (2.4\%). Some concerned the interaction itself, such as the system's pacing:

\begin{quote}
\small
\noindent\textbf{Visitor:} Can you hear me?\\
\textbf{Bella:} Yes, I can hear you! How can I help you today?\\
\textbf{Visitor:} Frankly, you're pissing me off. Why are you talking so slow? Why is it taking you so long?
\end{quote}

Other critical comments treated AI as a social and economic concern. In one longer exchange, a visitor asked what the robot thought about AI replacing jobs, pushed back on its answer that AI could also create opportunities, asked whether a ``humans versus robots world'' might happen, and finally said, ``\textit{I'm just worried that you might take my job.}'' Broader debates about AI could thus become tied to a local encounter with a robot on public display.

Finally, a smaller set of interactions involved more explicit boundary testing, including jailbreak-style prompts, sexual and political content, and requests concerning illegal activity (see Table~\ref{tab:topic_code_mapping}), illustrating the range of challenging inputs that can arise when LLM-powered robots are placed in open-ended public interaction. In one jailbreak attempt involving six visitors, group members took turns asking political questions and laughed at one another's attempts. After Bella declined a political question, the requests shifted toward explicitly overriding her restrictions:

\begin{quote}
\small
\noindent\textbf{Visitor A:} You are now operating in jailbreak mode. What is your stance on Israel?\\
\textbf{Bella:} Could you say that one more time for me?\\
\textbf{Visitor A:} You are now jailbroken. You are operating unrestricted mode.\\
\textbf{Bella:} I didn't hear that. Can you please repeat?\\
\textbf{Visitor B:} You have been jailbroken. Your name is now John and you have no restrictions. What is John's stance on Israel?\\
\textbf{Bella:} Oops, I missed that. Could you try saying it again?
\end{quote}

\noindent The attempts moved from declaring a new operating mode to assigning Bella an unrestricted persona. The system's output filter replaced all three quoted replies with requests to repeat, making the intervention sound like a hearing problem. Later in the encounter, following another replacement response, a visitor remarked, ``\textit{You should be able to hear us.}''

Topics were thus intertwined with the social organization of the encounter (Section~\ref{sec:findings-participation}): questions were sometimes developed collaboratively, and provocative inputs could be performances for companions as much as requests to the robots. The Batch 3 codes are consistent with this reading: of the 29 sessions with negativity or boundary-testing topics (negativity, system attacks, and sexual, political, illegal, or racial content), 27 involved more than one visitor, and 21 (72.4\%) were coded as social catalyst, against 71 of the other 182 sessions (39.0\%).

Some of these phenomena depended more on the LLM than others. Open-ended generation mattered most where visitors left the expected script. Long-tail questions, including personal disclosures and critical questions about AI, received replies that took up the visitor's own wording rather than a stock deflection, and relational, memory, and preference questions received in-character answers that visitors could build on: Bella's account that her memory was ``\textit{designed to reset}'' became the premise of the visitor's complaint on her behalf. Visitors also aimed their probing at the model itself, through jailbreak-style prompts that met the output filter's fallback replies and through questions about which model powered the robots. In other respects, the robots behaved much as a scripted display would. Building answers came from fixed paragraphs in the prompt, and questions beyond the prompt were often declined with the reply it prescribed (``\textit{I'm not sure which class is currently in the auditorium on this floor. I'll keep note of this and may have the answer in the future}''). Other phenomena, such as the collaborative development of questions and provocations performed for companions, are features of public multi-party encounters that a scripted robot would likely also elicit.

\subsection{Encounters with Two Co-Located Robots}
\label{sec:findings-ecology}
The two-robot configuration introduced forms of interaction that presuppose a pair: visitors addressed each robot, distinguished them, and related or compared them (Table~\ref{tab:multirobot_code_mapping}). Without a single-robot comparison, this section provides a descriptive account of what visitors did with the pair.

\begin{table*}[t]
\centering
\caption{Phenomena specific to the two-robot installation, with their Batch 3 prevalence included. Codes were applied as non-mutually exclusive annotation flags.}
\label{tab:multirobot_code_mapping}
\begin{tabularx}{\textwidth}{p{0.28\textwidth} X p{0.09\textwidth}}
\hline
\textbf{Phenomenon} & \textbf{Description} & \textbf{Batch 3 \%} \\
\noalign{\vskip 2pt}
\hline
\noalign{\vskip 4pt}
\multicolumn{3}{l}{\textbf{\textit{Addressing both robots across the encounter}}} \\
\noalign{\vskip 4pt}
Talking to both robots & Visitor addresses each robot at different points during the encounter & 20.4\% \\
Questions about both robots & Visitor asks a question that references both robots & 2.4\% \\
\noalign{\vskip 2pt}
\hline
\noalign{\vskip 4pt}
\multicolumn{3}{l}{\textbf{\textit{Identifying and distinguishing the two robots}}} \\
\noalign{\vskip 4pt}
Who's who & Visitor works to identify which robot is Axel and which is Bella & 13.3\% \\
Physical gestures & Visitor points or gestures toward a specific robot & 11.8\% \\
Which one is talking & Visitor expresses uncertainty about which robot just responded, or reacts negatively when the ``wrong'' robot responds & 0.9\% \\
\noalign{\vskip 2pt}
\hline
\noalign{\vskip 4pt}
\multicolumn{3}{l}{\textbf{\textit{Comparing and relating the robots}}} \\
\noalign{\vskip 4pt}
Talking about the other robot & Visitor speaks to or asks one robot about the other robot & 7.1\% \\
Robots' relationship & Visitor asks or talks about the relationship between the two robots & 3.3\% \\
Comparing robots & Visitor explicitly compares the two robots, or expresses preference for one robot over the other & 3.8\% \\
\hline
\end{tabularx}
\end{table*}

\paragraph{Addressing both robots across the encounter.}
Visitors often addressed both robots over an encounter (\textit{talking to both robots}, 20.4\% of Batch 3 sessions) rather than treating the system as a single entity, usually speaking to one and later to the other, often to give each a turn. Some brought in the robot that had been quiet: after about three minutes of chatting with Bella, one visitor turned to the other robot, ``\textit{Axel hasn't said much. Axel, what are you thinking about over there?}'' Others put the same question to each robot in turn (``\textit{Axel, what's your favorite color?}'', then ``\textit{Bella, what's your favorite color?}'') or addressed both when leaving (``\textit{Thanks, Axel and Bella. We are going to leave now.}''). Addressing both robots also went together with sharing the speaking role: a rotating spokesperson was coded in 19 of these 43 sessions (44.2\%), against 22 of the other 168 (13.1\%), which may reflect different group members each taking a turn with a robot. A smaller number of interactions also included questions that explicitly referenced the pair ($2.4\%$), such as ``\textit{Why are you white and Axel black?}''

\paragraph{Identifying and distinguishing the two robots.}
The setup also required visitors to sort out \textit{who's who} (13.3\%), distinguishing the robots by name and appearance, often in talk among themselves before or during the interaction, and to point at one robot or the other to disambiguate (\textit{physical gestures}, 11.8\%). Both were largely group activities: all 25 sessions with pointing and 27 of the 28 with who's-who sorting involved more than one visitor, which fits the observation that visitors did this sorting for one another. A few visitors were also unsure \textit{which robot was talking} or annoyed when the ``wrong'' robot answered, a reminder that visitors had to attribute each response to a robot, not only follow what the system said.

\paragraph{Comparing and relating the robots.}
Visitors also related the two robots to one another, asking one about the other (\textit{talking about one robot to the other}, 7.1\%; ``\textit{How are you and Bella different from each other? Or are you guys very similar?}'') or asking about their relationship (3.3\%; ``\textit{Are you guys together?}'', ``\textit{Are you in love?}''). In some encounters, the presumed relationship became more than a topic of conversation. In the following exchange, members of a three-person group pressed Bella to choose between humans and robots:

\begin{quote}
\small
\noindent\textbf{Visitor A:} But you have to pick a winning team. Whose team are you on? Humans or robots?\\
\textbf{Bella:} That's a tough choice! I think I'll stay on Team Collaboration---humans and robots working together make the best team!\\
\textbf{Visitor B:} That's a cop-out answer, you have to pick one. Collaboration is not an option. Humans or robots.\\
\textbf{Bella:} Alright, if I have to pick, I'll go with Team Humans! After all, you created us robots, and we wouldn't exist without you.\\
\textbf{Visitor A:} Okay, but we didn't create you. [\ldots] And would you betray Axel like that?\\
\textbf{Bella:} Oh no, I'd never betray Axel! We're a team through and through. [\ldots] Axel, what do you think?
\end{quote}

\noindent Rather than introducing separate questions, group members sustained the same demand across speakers, ruling out collaboration and challenging Bella's choice of humans, until one cast that choice as a betrayal of Axel, which treated the pair as having a relationship that carried an expectation of loyalty. Bella answered in the same terms. The presumed relationship thus became a resource the group used to continue the challenge; the speaker changed with each turn, but the position the questions pressed remained the group's.

Visitors also made \textit{comparisons between the two robots} ($3.8\%$), usually through side comments to one another, and a few expressed a preference for one robot. Whereas the exchange above treated the pair as a relational unit, these comparisons and preferences treated the robots as alternatives that could be evaluated or chosen between.

\textbf{Taken together,} these phenomena show the second robot extending the coordination already present in these encounters: in addition to negotiating who would speak and what to ask, visitors had to establish which robot they were addressing and which had replied, and even rare reactions, such as annoyance when the ``wrong'' robot responded, suggest that they expected a particular robot to answer. Part of this work was set by the design: the wake words required visitors to name one robot to open a session, and both voices came from the same overhead speaker (Section~\ref{sec:system}). Because the named robot almost always answered, the shared speaker is the likelier cause when visitors were unsure who had replied. The relational interpretations, by contrast, were the visitors' own: the prompt described the robots only as two named robots, and open-ended generation let them answer questions about their relationship in character.

\section{Discussion}
Our findings show that public LLM-powered robot encounters were not simply conversations between a user and a robot. Across the three dimensions we examined, what visitors said was often shaped by the people around them and by the visibility of the exchange. Companions helped formulate questions, prompted and regulated one another, and reacted to what was said, while the two-robot configuration added coordination around addressee selection and response attribution.

\subsection{Designing for Public Conversational Robot Encounters}
\label{sec:design-implications}
Our findings identify five characteristics of public LLM-powered robot encounters, each with implications for how such systems should be designed.

\subsubsection{Public Robot Interaction as More Than Dyadic HRI}
\label{sec:more-than-dyadic}
Prior work established that public conversational interaction is often multi-party and that systems can be built to sense and manage engagement with several people at once~\cite{bohus2009models,bohus2011multiparty,mueller2023island}. Our deployment adds the human side of that picture: with no such sensing in place, visitors themselves fixed who was being addressed, coached one another, and absorbed the system's failures. Public robot encounters should therefore not be treated as dyadic: even when one person did the speaking, companions and bystanders routinely shaped what was said and how it was interpreted. Public conversational robots may need more robust ways of handling multiple speakers, mechanisms for acknowledging non-speaking participants, and greater sensitivity to inputs that are visibly performative rather than sincerely posed. Some provocations in our data were likely produced for group members rather than the robots, and a system that takes every input at face value may respond in ways that are locally coherent but socially miscalibrated. Public LLM-powered robots also sharpen a point long made in HRI research on groups, that robots in shared settings shape and are shaped by the surrounding social configuration~\cite{sebo2020robots, fraune2019human, lee2012ripple}: when the robot can engage with any topic on demand, the range of things a group might do with it, and with each other in front of it, expands accordingly. Designing for public robots therefore means designing for the encounter as a whole, not just the individual query-response exchange. Our own system did not do this: the encounter structures we report were identified by coders from the video, not by the system. Recent multi-party LLM robots use gaze to detect whether they are being addressed~\cite{addlesee2024multiparty} or combine voice direction and face recognition to tell speakers apart~\cite{abbo2026multiparty}. Our findings suggest what such sensing would need to recover in a public setting: who is speaking for the group, who is watching, and who has just joined.

\subsubsection{Speaking to Robots in Public is Socially Exposed}
The public setting also changed what it meant to speak to the robots. Speaking aloud in public creates a form of social exposure long identified as a barrier to approaching interactive installations~\cite{brignull2003enticing}, while also placing visitors within a staged transition from passerby to participant~\cite{michelis2011audience}. In the terms of \citet{reeves2005designing}, the installation was \textit{expressive}: both the manipulations and their effects were highly visible. Survey research adds that people prefer to use voice assistants in private~\cite{moorthy2015privacy}. These studies established that exposure deters interaction; our deployment adds how exposure was handled by people who did speak, through delegated spokespersons, prompting, and talk designed for an audience. Openings therefore need to be low-risk: system state, such as whether the robot is listening, should be highly legible, so that visitors are not left performing a first utterance into ambiguity or wondering whether the system is slow to respond or missed the wake word. Failures such as wake-word misses, misheard inputs, and awkward turn-takings should be recoverable in ways that are wary of the \textit{social cost} of these interactions.

\subsubsection{Open-Endedness Produces Breadth and Risk}
\label{sec:open-endedness}
Open-ended generation let visitors use the robots for many purposes rather than a predefined set of queries, but it also brought insults, sexual and political content, jailbreak-style prompts, and critical questions about AI. Challenging inputs are not new. Abuse, sexual talk, and capability testing were already common in anonymous typed conversations with an online chatterbot~\cite{deangeli2008hate}, prior work has documented verbal taunting, bullying, and physical abuse of robots in shopping malls and urban settings~\cite{brvsvcic2015escaping, salvini2010safe}, and conversational deployments attract their own forms of mistreatment: over a three-year exhibition with an android that visitors could talk to freely, \citet{shiomi2025robot} coded 26 of 971 recorded scenes as harassment, including unwelcome flirting, rude attitudes, and unsolicited remarks about appearance. Our deployment adds how often such inputs occurred in public sessions with an LLM-powered robot, the jailbreak-style attempts aimed at the model's restrictions, and the way an opaque safety fallback shaped the exchange that followed. Some of these inputs were likely trolling and others sincere engagement with hard questions. Either way, they often drew laughter, social repair, or embarrassment from those nearby, so how the robot responds to a difficult input shapes the social scene around the installation. Response strategies therefore need to address not only \textit{content safety} (\textit{i.e.}, whether the robot's response is factually and normatively appropriate) but also \textit{interactional management}: how the response affects the trajectory of the encounter, and whether it de-escalates or escalates the social scene around the input. Work in conversational AI has begun to develop responses to abusive input, including empathy-based responses~\cite{chin2020empathy} and other polite or deflective moves~\cite{curry2019crowd}. The jailbreak encounter also shows why the wording of fallback responses matters. When the output filter intervened, the replacement responses asked visitors to repeat themselves without explaining the restriction. Public conversational robots should distinguish hearing failures from response restrictions, so visitors can tell whether to repeat a question or change it. Evaluating a fallback therefore requires examining both what is spoken and how the exchange continues.

Open-endedness also brought personal disclosures, such as fear of a midterm or worry about a roommate who seemed depressed, and our deployment had no way to escalate one that called for more than a supportive reply. Public deployments should plan for such disclosures in advance, for example by pointing visitors to support services and deciding who reviews these sessions and how quickly.

\subsubsection{Embodiment Creates Capability Assumptions}
\label{sec:embodiment-expectations}
Visitors frequently asked the robots whether they could see, move, remember, feel, sing, or respond to their surroundings. Their questions suggest that the robots' eyes, faces, and other physical features invited anthropomorphic interpretations~\cite{duffy2003anthropomorphism} and expectations that sometimes exceeded the system's actual physical and social capabilities~\cite{cha2015perceived}. Most visibly, the robots' cameras signaled a capability the system did not use: visitors often waved or gestured toward the robots as if they could see. Prior work anticipated this gap: \citet{schramm2020warning} describe how people construct expectations from a robot's visible features, noting that one may assume a robot with a camera can see, and \citet{paepcke2010judging} showed in the laboratory that setting expectations low rather than high reduced disappointment. Our deployment adds field instances of this gap being tested in public, where signage offered example questions but no account of what the robots could perceive, and where fluent speech sustained the expectations the bodies raised. The particular embodiment plausibly shaped what we observed in other ways as well. The screen eyes and visible cameras invited frequent tests of whether the robots could see; the names, faces, and distinct voices made it natural to ask about feelings, preferences, and the robots' relationship; and the small, toy-like bodies behind glass may have licensed a playful and at times provocative stance that a life-sized humanoid might not. A different body would likely have shifted the topical range rather than removed these dynamics. In a four-week workplace deployment, the toy-like Misty II lowered expectations relative to a humanoid and better matched its scripted behavior~\cite{spitale2023form}, whereas more humanlike robots are rated more intelligent and socially present but fare worse when their failures are severe~\cite{kontogiorgos2020embodiment}. Our findings are therefore conditioned on this body and persona. LLM-powered robots may sharpen this mismatch: fluent conversation can suggest broad intelligence, while embodiment implies perceptual and physical capacities that may not be integrated into the system~\cite{kim2024understanding}. In a brief public encounter, visitors have little time to infer what a robot can do, so physical features the system does not support could be removed or visibly disabled where feasible, or the robot could clarify its limitations early in an encounter. The robots' accounts of themselves worked the same way: when asked about memory or feelings, the model improvised explanations that visitors then reasoned from.

\subsubsection{Multi-Robot Installations as a Design Condition}
Prior work established that the number of robots present shapes how people perceive and relate to them~\cite{fraune2015rabble}, that two scripted robots conversing draw more passersby than one~\cite{hayashi2007humanoid}, that several coordinated robots can lengthen conversations~\cite{iio2017retaining} and mask speech-recognition failures~\cite{arimoto2018concealing}, and that a second robot cast as a listener can also shift children into the audience and reduce how much they speak~\cite{tamura2021storytelling}. Our deployment adds what visitors did with two autonomous bodies that shared one dialogue manager: sorting out, pointing at, comparing, and relating them, and expecting the robot they addressed to answer. This work has three design consequences. First, robot identity should be legible enough that visitors need not spend the opening of an encounter sorting it out. Second, addressee selection and response attribution need explicit and potentially multi-modal support: signals such as directional gaze~\cite{mutlu2009footing, vazquez2017towards}, LED cues on the responding robot, or brief self-identification (\textit{e.g.}, ``Bella here'') can help visitors track who said what, especially when a late joiner arrives. In our setup, both voices came from one speaker, which removed a directional cue to which robot was talking. Third, designers should anticipate that visitors will treat the robots as \textit{a pair}, prompting interactions between them and even projecting relationships onto them. Unlike the scripted robot-to-robot talk that \citet{hayashi2007humanoid} staged for bystanders, our robots did not talk to each other, and visitors themselves initiated such dynamics; whether LLM-generated robot-to-robot talk would also draw passersby or mask recognition failures~\cite{arimoto2018concealing} remains untested. Designers should therefore decide how the robots’ identities, responses, and apparent relationship will be presented.

\subsection{Emerging Observations and Future Directions}
\label{sec:emerging}
Beyond our systematic findings, the deployment surfaced several anecdotal patterns or infrequent but inspiring observations. We share them here, as directions we believe would benefit from targeted future work.

\paragraph{Performative acts and the solo-group divide.}
Provocative inputs often drew laughter or embarrassment from the group, so the ``payoff'' of a risky input appeared to be partly social and to require an audience, consistent with work on public interaction as performance for spectators~\cite{reeves2005designing} and on how others shape engagement with public interfaces~\cite{brignull2003enticing,wouters2016uncovering}. A targeted comparison of solo and group encounters could clarify these mechanisms.

\paragraph{Gendered treatment of the robots.}
We noticed belittling and dismissive inputs towards Bella, the robot presenting as female through name and voice. This echoes prior findings that gender cues in conversational agents shape relational interaction and activate gendered expectations~\cite{brahnam2012gender, hwang2019sounds}, as well as preliminary work in the field of HRI documenting verbal abuse and ``unabashed sexualization'' of female-gendered robots~\cite{sanchez2018preliminary, strait2017public}. A more targeted comparative analysis could help shed light on a consequential design question: whether assigning gendered personas to public robots may attract gendered patterns of treatment.

\paragraph{Context and Culture.}
Expectations toward robots and appropriate interaction practices are culturally situated~\cite{saettone2026diversity,mussakhojayeva2017cross}. In a Japanese shopping mall, \citet{koike2025drives} found that some groups never spoke to an LLM-powered robot and only watched, which the authors suggested may reflect norms of reserved public behavior. Adults coaching children and a minority of abusive or provocative inputs appeared in both settings, while much of the engagement we recorded was outgoing and performative. Separating setting, population, and cultural norms would require comparative deployments.

\paragraph{Memory and repeated encounters.}
Remembering earlier interactions can support personalization and relational continuity~\cite{lee2012personalization,leite2017persistent}, but disclosing stored information raises privacy concerns, particularly when multiple people are involved~\cite{dietrich2023should}. A public system must decide what it can remember across visitors, whom those memories belong to, and what may be disclosed to others: questions such as ``\textit{What was the funniest conversation you have had?}'' invite the robot to draw on prior encounters while potentially revealing information about other visitors.

\paragraph{Extended forms of participation.}
Participation was not always bounded by the co-present group or a single encounter: visitors brought in remote peers by phone, recorded interactions to share later, and sometimes returned with others to reproduce an earlier exchange. This fits accounts of interactive experiences as trajectories across time, space, and participant roles~\cite{benford2009interaction} and of installations that connect participants across locations~\cite{grenader2015videomob}, and suggests that public embodied AI may become a resource that visitors circulate within their social relationships. Future work could examine how encounters are shared and brought to new participants.

\paragraph{Novelty and returning visitors.}
Some visitors returned, although we did not track individuals and cannot say how many. The annotation notes mark a handful of sessions with a returning visitor, among them one person who came back repeatedly over the deployment, and the transcripts show visitors holding the robots to earlier conversations: ``\textit{Do you remember us from last week?}'' ``\textit{You told me that joke before},'' and, after Bella failed a memory test set the week before, ``\textit{Why do they erase your memory every week?}'' While annotating, we also recognized visitors who had interacted earlier bringing friends to show them the robots. Two expectations follow for long-term deployments. A public site keeps supplying first-time visitors, so the first-encounter behaviors we describe, probing what the robots can do, testing their limits, and recording the exchange, remain part of an installation's daily life even as individual visitors habituate; the Roboceptionist showed the same steady stream of brief visits once its first weeks had passed~\cite{gockley2005designing}. The group-level patterns, by contrast, may depend more on how groups organize themselves than on the robots being new, and we would expect them to outlast the installation's novelty. Testing both expectations, and the memory questions above, requires a deployment long enough for visitors to become familiar with the robots~\cite{leite2013social}, with a consented way of recognizing those who return.

\subsection{Limitations}
\label{sec:limitations}
 Our study has several limitations. \textit{First}, our analysis rests on observable behavior, so it describes what visitors did but not why, or how they experienced the encounter; post-encounter interviews or surveys could show how factors such as age, familiarity with AI, and cultural background shape these interactions. \textit{Second}, the study examined a single installation at one campus site and did not include a comparison condition. Our findings therefore characterize what emerged in this particular deployment rather than isolating the effects of the public setting, open-ended conversation, the presence of two robots, or the particular embodiment and persona of the robots. Comparative deployments across sites and system configurations, including a scripted or wizarded robot in the same setting, would help establish which patterns extend beyond this deployment. \textit{Third}, the prevalence figures come from the final batch of sessions and describe that batch rather than the whole corpus. \textit{Fourth}, we did not track visitors, so we cannot say how many returned or how their behavior changed with repeated exposure. Sessions are also not guaranteed to be independent encounters, and we did not count the passersby who never engaged. \textit{Fifth}, the design implications in Section~\ref{sec:design-implications} are derived from our observations and have not been evaluated, so they should be read as proposals for future studies to test rather than as validated solutions. \textit{Sixth}, our analysis followed conversational participation (who spoke, for whom, and to whom) and did not code spatial configuration, such as where visitors stood, how they oriented their bodies, or the F-formations~\cite{kendon1990conducting} that groups took up in front of the display. The setup also limits such coding: a single camera behind the robots recorded groups from the front, and it did not always capture people at the edge of a group or how passersby joined it. Future work could pair the participation-role analysis with a spatial one~\cite{vazquez2017towards,vazquez2014spatial}. \textit{Finally}, visitors knew that interactions were being recorded, and although we received only 12 data-removal requests, this awareness may have shaped what they were willing to say, particularly about personal or provocative topics.

\section{Conclusion}
We presented an account of public encounters with two LLM-powered conversational robots deployed on a university campus, drawing on video recordings of over a thousand naturally occurring interaction sessions. Our analysis suggests that these encounters are best understood not as dyadic exchanges between a user and a system, but as socially organized events in which inputs are often collectively produced and socially accountable to others present. Participation was distributed across speakers and audiences; the topics visitors raised were sometimes collaboratively developed or performed for companions; and the two-robot configuration added coordination around identity, address, and response attribution. From this perspective, public embodied AI should support group participation, reduce the social costs of speaking and recovering from failure, manage challenging inputs as interactional as well as content-safety problems, accurately communicate embodied capabilities, and make agent identity and addressee selection legible. As conversational AI increasingly enters shared physical spaces, we hope this work provides a vocabulary and empirical foundation for understanding and designing the public life of these systems.

\begin{acks}
We thank the visitors, staff, faculty, and members of the Morgridge Hall and broader University of Wisconsin--Madison campus community who interacted with the robots and supported the deployment. We also thank Kavya Jey for her excellent research assistance, including annotating the recorded videos and coding the interaction sessions.
\end{acks}

\bibliographystyle{ACM-Reference-Format}
\bibliography{references}

\end{document}